\pdfoutput=1
\documentclass{article}
\usepackage{iclr2027_conference,times}
\usepackage{amsmath,amssymb,bm}
\usepackage{graphicx,booktabs,tabularx,array,multirow}
\usepackage{xcolor}
\usepackage{algorithm}
\usepackage{algpseudocode}
\usepackage{hyperref}
\usepackage{url}
\usepackage{xurl}
\hypersetup{
  colorlinks=true, linkcolor={blue!50!black}, citecolor={blue!50!black}, urlcolor={blue!50!black},
  pdftitle={HarnessNet: From Engineered Harnesses to Unified Neural Feedback Control},
  pdfauthor={ZiYi Dong, Hao Li, Weijian Deng, Yunhe Su, Liang Lin, Pengxu Wei}
}

\definecolor{draftaccent}{HTML}{9C4034}
\newcommand{\method}{HarnessNet}

\newcolumntype{Y}{>{\raggedright\arraybackslash}X}
\definecolor{okgreen}{HTML}{1BAF7A}
\definecolor{nogray}{HTML}{B9B8B3}
\newcommand{\ok}{{\color{okgreen}$\checkmark$}}
\newcommand{\no}{{\color{nogray}$\times$}}

\title{HarnessNet: From Engineered Harnesses\\to Unified Neural Feedback Control}

\newcommand{\authname}[1]{\makebox[\dimexpr0.5\textwidth-2\tabcolsep-2pt\relax][l]{#1}}

\author{%
\authname{ZiYi Dong\thanks{Equal contribution.}} \\
Sun Yat-sen University \\
\texttt{dongzy6@mail2.sysu.edu.cn}
\AND
\authname{Hao Li\footnotemark[1]} \\
Nankai University \\
\texttt{2120250784@mail.nankai.edu.cn}
\And
\authname{Weijian Deng} \\
Tsinghua Shenzhen International \\
Graduate School, Tsinghua University \\
\texttt{dengwj16@sz.tsinghua.edu.cn}
\AND
\authname{Yunhe Su} \\
Independent Researcher \\
\texttt{Yunhe.Su@outlook.com}
\And
\authname{Liang Lin\thanks{Corresponding author.}} \\
Sun Yat-sen University \\
Peng Cheng Laboratory \\
\texttt{linliang@ieee.org}
\And
\authname{Pengxu Wei} \\
Sun Yat-sen University \\
Peng Cheng Laboratory \\
\texttt{weipx3@mail.sysu.edu.cn}
}

\iclrfinalcopy
\begin{document}
\maketitle
\lhead{Preprint}
\begin{abstract}
An LLM agent is shaped not only by its language model, but also by the
\emph{harness} that runs it: the control logic that decides what context the
model sees, which proposed commands are executed, when to call the model again,
and when to stop. These decisions are central to long-horizon agent performance,
yet existing harnesses are typically hand-engineered or obtained through search
over harness programs, and remain fixed after deployment.
We introduce HarnessNet, a neural feedback controller that learns the harness
while keeping the LLM frozen. At each step, HarnessNet reads the interaction
history and emits one executable control: request the LLM, execute a previously
proposed command, read an environment output, or finish. Controls can reference
earlier replies or observations instead of regenerating them, allowing long
outputs to be reused exactly. The controller is first trained to imitate an
engineered harness, then improved from task success by comparing multiple
attempts on the same task, without gradients through the LLM or environment.
On AppWorld, HarnessNet matches and then surpasses engineered control.
Imitation alone reaches 86.0\% success on all 57 development tasks, matching the
Meta-Harness baseline under the same budgets. Two reward-driven updates from
only 48 training attempts raise success to 91.2\%, outperforming both the
imitation controller in the same evaluation and the engineered harness. The
newly solved tasks mainly come from cases where imitation previously produced
invalid controls or exhausted its interaction budget, showing that learning
improves how the agent is run rather than the frozen LLM itself.

\end{abstract}

\section{Introduction}
\label{sec:introduction}

An LLM agent is more than its language model. To complete a long-horizon task
across applications, such as settling a shared bill, the model may be able to
write the right API calls, but another component must decide what the model
sees, which proposed commands are executed, how failures are handled, and when
the task should stop. This surrounding control program is the \emph{harness}.
It coordinates the model over many interaction steps and can determine task
success even when the underlying LLM is unchanged. Recent work has shown that
agents can be substantially improved by modifying only this harness, through
better reusable context or automated search over harness code
\citep{ace,metaharness}.

Existing harnesses, however, are still engineered rather than learned. Their
knowledge about how to run an agent is encoded in prompts, rules, and code
written by humans or proposed by a search procedure. Once deployed, such a
harness remains fixed: it does not improve from the outcomes of the tasks it
executes, and further gains require another round of manual design or search.
This raises a natural question: can the harness itself be turned into a neural
controller that is initialized from an existing harness and then improves from
task outcomes, while the LLM remains frozen? This is challenging for three
reasons. The LLM and environment are black boxes, so gradients cannot pass
through them. Feedback is usually delayed until the end of a long episode that
may contain hundreds of control decisions. Moreover, every controller output
must be executable, since a single malformed control can terminate the task.

\begin{figure}[t]
\centering
\includegraphics[width=\linewidth]{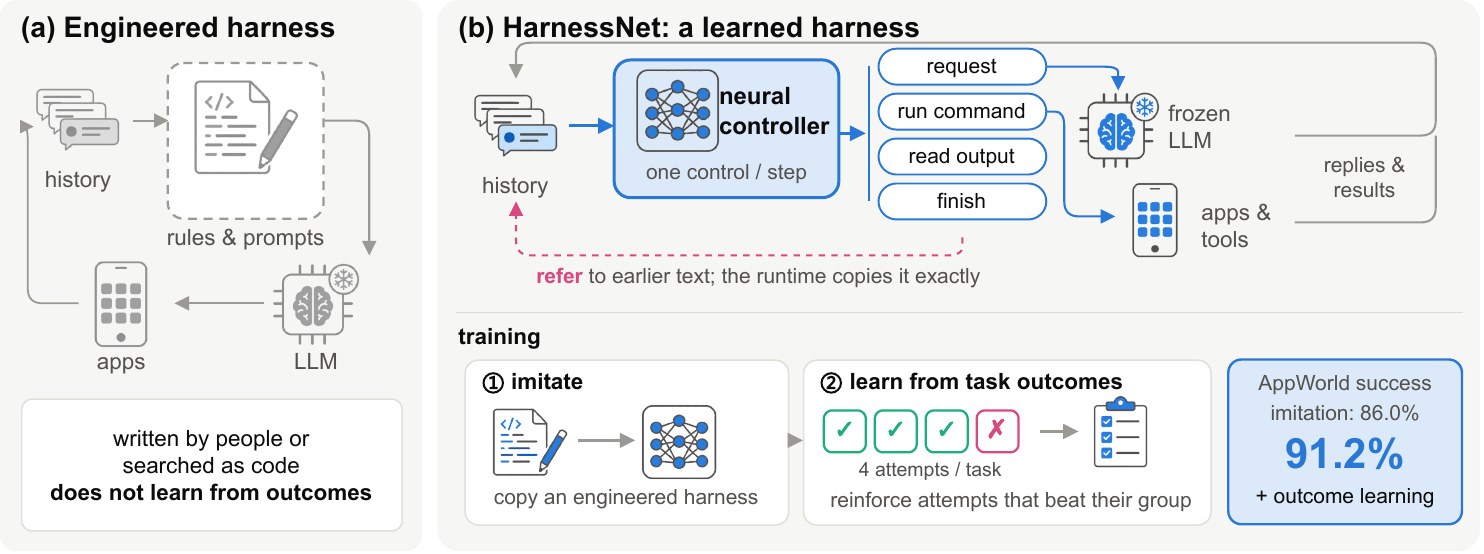}
\caption{\textbf{HarnessNet turns the harness into a learned controller.}
(a) An engineered harness: rules and prompts, written by people or found by
code search, decide what the LLM sees and which commands run, and they stay
fixed. (b) HarnessNet: one neural controller reads the history and issues one
control per step to the frozen LLM and the apps; controls can refer to earlier
text, which the runtime copies exactly. The controller first imitates an
engineered harness and then reinforces the attempts that beat their group,
reaching 91.2\% success on AppWorld.}
\label{fig:overview}
\end{figure}

We introduce \method{}, a learned neural harness for controlling a frozen LLM
agent (Figure~\ref{fig:overview}). At each step, the controller reads the interaction history and emits one
executable \emph{control}: request the LLM, execute a command previously
proposed by the LLM, read an environment output, or finish the task. Two design
choices make this policy practical to learn. First, controls can refer to
earlier replies or observations instead of regenerating them. The runtime then
copies the referenced content exactly, allowing long model outputs and tool
results to be reused without corruption. Second, each control is factorized into
an operation, which specifies what to do, and arguments, which specify how to do
it. This factorization exposes the agent-level decision itself as a target for
learning and exploration.

Training proceeds in two stages. \method{} first uses behavioral cloning (BC) to
imitate an existing harness, acquiring reliable request construction, command
dispatch, observation reuse, and stopping behavior. It is then improved from
task outcomes: for each training task, the controller produces several
attempts, the task evaluator assigns binary success or failure, and attempts
that outperform their group are reinforced \citep{rloo,grpo}. Only the
controller is updated; no gradient through the LLM or environment is required.
For the hidden-state variant, which routes decisions through learned internal
control states, a zero-initialized residual ensures that reinforcement learning
starts exactly from the BC policy.

We evaluate \method{} on AppWorld \citep{appworld}. The behavioral-cloning
controller completes 49 of 57 development tasks, matching the engineered
Meta-Harness at 86.0\% success under the same budget. Outcome-based learning
then improves beyond imitation: two updates, computed from only 48 training
attempts on task families outside the development set, raise success from
82.5\% to 91.2\% in a matched evaluation, with seven tasks gained and two lost.
The learned controller therefore outperforms both its own imitation starting
point and the engineered harness. Error analysis shows that six of the seven
newly solved tasks are cases where the imitation controller had produced an
unusable control or exhausted its interaction budget. Thus, feedback improves
how the agent is run rather than the frozen LLM itself. We further show that,
after imitation, ordinary sampling rarely changes the selected operation, while
a separate operation temperature expands operation-level exploration from zero
to 15 of 24 probe states.
Our contributions are threefold:
\begin{itemize}
    \item We formulate the agent harness as a learnable neural feedback policy
    over a frozen LLM, making the control layer of an agent the object of
    learning.

    \item We design \method{}, which combines reference-based controls,
    operation--argument factorization, imitation initialization, and
    outcome-based reinforcement learning. We instantiate it as a
    direct-text controller for task-level learning and as a hidden-state
    controller whose zero-initialized residual starts reward learning exactly
    from the imitation policy.

    \item We show on AppWorld that a learned harness can match an engineered
    one and then improve to 91.2\% success from task feedback. We further
    analyze which control behaviors change and how exploration can be directed
    at the level of harness decisions.
\end{itemize}

\section{Related Work}
\label{sec:related}
\textbf{Agent interaction and harness optimization.}
ReAct organizes model reasoning around environment interaction
\citep{react}. More recent methods optimize reusable context or the software
that governs this interaction: ACE evolves context from experience, and
Meta-Harness searches over harness implementations \citep{ace,metaharness}.
These methods show that substantial agent behavior resides outside the
LLM weights. HarnessNet studies a complementary learning object:
a parameterized policy that selects harness controls from the evolving
history. A frozen harness provides an initialization target and a practical
execution reference.

\textbf{Learning policies around a black-box model.}
Advisor Models learn to steer a frozen worker, and prompting policies distill
experience into multi-step guidance \citep{advisor,promptingpolicies}.
HarnessBridge learns observation projection and action admission with a shared
policy; offline harness RL learns structural execution actions from terminal
rewards \citep{harnessbridge,offlineharness}. EvoHarness-RL studies learned
interactions with an external workspace \citep{evoharness}. HarnessNet places
context selection, requests, dispatch, and stopping behind one control interface.
Its specific focus is the factorization of history into control states and of
those states into an operation and its executable arguments.

\textbf{Reinforcement learning for LLM agents.}
Reinforcement learning has become a central tool for improving LLMs, from
reasoning with group-relative objectives \citep{grpo,deepseekr1} to multi-turn
agents trained in web, game, and app environments
\citep{archer,webrl,ragen,loop}; LOOP, for example, trains the acting model
directly on AppWorld \citep{loop}. These methods update the weights of the LLM
that acts. Closer to our setting, RLPrompt and Retroformer train a smaller model
with policy gradients to steer a frozen LLM through prompts or reflections
\citep{rlprompt,retroformer}. HarnessNet instead learns the complete harness
policy, covering context construction, model invocation, command dispatch, and
stopping, while the LLM remains a frozen black box.

\textbf{Continuous conditioning and policy optimization.}
Prefix-tuning and prompt tuning learn continuous inputs for accessible language
models \citep{prefix,prompttuning}; HarnessNet uses continuous conditioning only
inside a local compiler whose output is an executable control, so the remote LLM
remains a black box. This distinction is important because the learned
continuous state never needs to be interpreted by, or backpropagated through,
the deployed LLM. Latent-action policies similarly separate decisions from
their language realization \citep{larl,cola}, while HarnessNet grounds this
separation in executable harness controls. Behavioral initialization connects
to imitation learning \citep{dagger}, outcome-based updates to policy-gradient
methods \citep{policygradient,ppo}, and the overall formulation to stochastic
control \citep{bertsekas2019,kaelbling1998}.

\section{Harnesses as Feedback Policies}
\label{sec:formulation}
\textbf{State, history, and control.}
Let $x$ be a task, $e_t$ the execution environment, and $h_t$ the causal history
available before decision $t$. The history contains the task description,
LLM replies, environment observations, previous controls, and remaining
budgets. A harness policy chooses a serialized control
$u_t\sim\pi_\Theta(\cdot\mid h_t)$. Each control consists of an operation and
its arguments, such as a new model request, a command dispatch, or a stopping
decision. The policy therefore acts on the organization of the agent's
computation as well as its interaction with the environment.

The materializer $\Phi$ resolves references in a control against the available
history. The resulting action $a_t$ is processed by the frozen LLM
$q$ or execution kernel $K$:
\begin{equation}
 u_t\sim\pi_\Theta(\cdot\mid h_t),\qquad
 a_t=\Phi(h_t,u_t),\qquad
 h_{t+1}\sim P_{q,K}(\cdot\mid h_t,a_t).
 \label{eq:interaction}
\end{equation}
A request operation invokes $q$ and records its response. Read and execution
operations interact with $K$; a finish operation terminates the episode.
Responses and execution outcomes become available to the next decision.
This gives all operations a common feedback loop while allowing the controller
to use an existing model output without requesting it again.

\textbf{Control responsibility.}
The boundary between policy and kernel determines what is being learned.
The policy selects the information to send, the request content, the operation,
and its timing. The kernel resolves named resources, checks permissions and
budgets, and executes the declared action. The kernel runs only commands that
the LLM produced earlier in the episode. A request
may reuse text generated by the controller earlier in the same trajectory.
Consequently, reusable strategy can reside in controller parameters and causal
history, rather than in a hand-written playbook.

\textbf{Trajectory objective.}
We evaluate decisions by their consequences for the entire task:
\begin{equation}
 \mathcal J(\Theta)=\mathbb E_{\tau\sim\pi_\Theta,P_{q,K}}
 \left[R(\tau)\right].
 \label{eq:objective}
\end{equation}
Here $R$ measures the task outcome, and every episode runs under fixed
execution budgets. Those budgets also enter $h_t$, allowing the controller to
condition its decisions on the remaining opportunities to interact. The same
objective connects information acquisition, execution, and stopping: the value
of a control includes the future decisions it enables.

An observation that changes a later request can therefore have value even if it
does not immediately change task state, while an unnecessary call consumes an
opportunity to act later. HarnessNet learns these control decisions
from history rather than requiring a hand-designed Markov state.

\section{HarnessNet}
\label{sec:method}
HarnessNet is a learned policy over executable controls. We first describe the
control interface that every HarnessNet controller uses
(Section~\ref{sec:controls}) and two ways of parameterizing the policy
(Section~\ref{sec:parameterizations}). We then describe the two training
stages, imitation of an engineered harness and outcome-based reinforcement
learning (Sections~\ref{sec:bc}--\ref{sec:feedback} and
Algorithm~\ref{alg:training}), and a residual that lets the hidden-state
controller start reward learning exactly from its imitation policy
(Section~\ref{sec:residual}).

\subsection{Executable Controls with References}
\label{sec:controls}
Each control $u_t=(o_t,b_t)$ consists of an operation $o_t$, which specifies
what to do, and arguments $b_t$, which specify how to do it. The operations
request an LLM reply, run a command, read an environment output, or finish the
episode; Appendix~\ref{app:implementation} lists the complete runtime
interface. Every controller therefore defines a distribution of the form
\begin{equation}
 \pi_\Theta(u_t\mid h_t)
 =\pi_\Theta(o_t\mid h_t)
   \prod_{j=1}^{L_t}\pi_\Theta(b_{t,j}\mid h_t,o_t,b_{t,<j}).
 \label{eq:factor}
\end{equation}
The operation factor makes the agent-level decision explicit: whether to ask
the model, act in the environment, inspect a result, or stop. The
autoregressive factor supplies the content of that decision, such as a request
body or a reference to an existing command.

\textbf{References separate selection from transport.}
A control can contain literal text, a reference to an earlier observation, or a
composition of available resources. The materializer expands the selected
resources after generation. For example, a controller can construct a new
request from its current instruction and a prior execution result. Its learned
decision is which result to include and how to use it; the recorded result is
copied exactly by the runtime. This division keeps information selection inside
the policy while reusing the environment's existing representation of the data.

\begin{figure}[t]
\centering
\includegraphics[width=\linewidth]{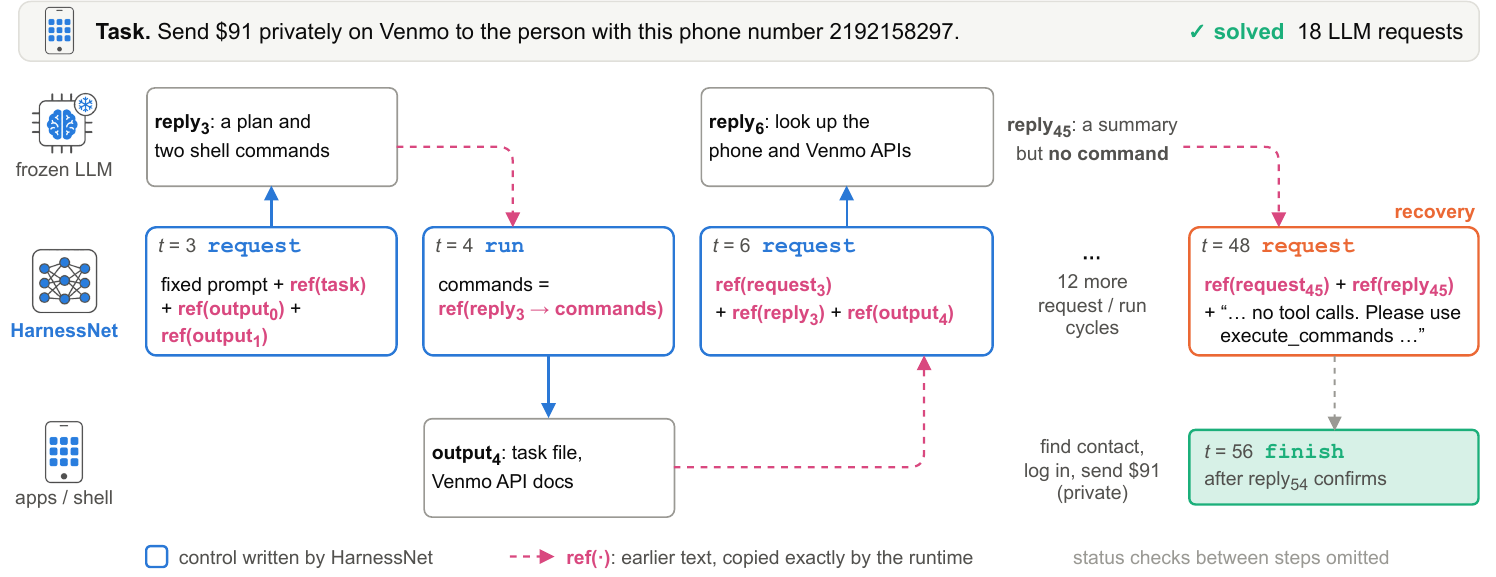}
\caption{\textbf{A recorded HarnessNet episode on AppWorld.} The GRPO
controller solves the task with 18 LLM requests; the episode is condensed and
status checks are omitted. Each blue box is a control written by HarnessNet,
and subscripts give the step that produced a piece of text. At $t=4$ the
controller runs the two commands proposed in reply$_3$ by reference, without
requesting the LLM again. At $t=6$ it builds the next request from the
previous request, the reply, and the new output, all copied exactly by the
runtime. When reply$_{45}$ contains no command, the controller adds a short
corrective message and requests again ($t=48$), and it finishes after the LLM
confirms completion.}
\label{fig:episode}
\end{figure}

Figure~\ref{fig:episode} shows these controls in a recorded AppWorld episode.
The controller runs the commands proposed in an LLM reply by referring to that
reply, without requesting the LLM again. It builds each new request by
referring to the previous request, the latest reply, and the new output, so the
growing conversation is never retyped. When a reply contains no command, it
adds a short corrective message and requests again.

\subsection{Two Controller Parameterizations}
\label{sec:parameterizations}
\textbf{Direct-text controller.}
The first parameterization is a LoRA-adapted language model
\citep{lora} that reads the serialized history and writes the control as
structured text. A grammar mask admits only well-formed controls, and the
leading field of every control names its operation, so
Equation~\ref{eq:factor} is the chain rule over the generated tokens. We use
this controller in all task-level experiments.

\textbf{Hidden-state controller.}
The second parameterization places the decision behind an explicit control
state. Given history $h_t$ and control-register inputs $R$, an encoder
constructs
\begin{equation}
 H_t=F_\theta(h_t;R)\in\mathbb R^{m\times d},\qquad
 Z_t=A_\phi(H_t),
 \label{eq:harnessnet}
\end{equation}
with $m=128$ control positions. The encoder integrates observations and
previous decisions; the adapter maps their hidden states to the conditioning
space of a local compiler, which receives a static description of the
operation interface and the state-dependent prefix $Z_t$. The compiler
implements the two factors of Equation~\ref{eq:factor} with separate modules:
\begin{equation}
 \pi_\Theta(u_t\mid h_t)
 =g_\omega(o_t\mid H_t)
   \prod_{j=1}^{L_t}D_\psi(b_{t,j}\mid Z_t,o_t,b_{t,<j}).
 \label{eq:compiler}
\end{equation}
The operation head $g_\omega$ uses pooled register features; the argument
decoder $D_\psi$ uses a soft prefix and hidden-state modulation. Different
harness operations thus share one information source and one pathway for
learning. Because the operation distribution is an explicit output, this
controller lets us measure and steer exploration at the level of operations
(Section~\ref{sec:exploration}).

\subsection{Behavioral Initialization}
\label{sec:bc}
An existing harness supplies demonstrations $(h_t,u_t^*)$, fitted by maximum
likelihood:
\begin{equation}
 \mathcal L_{\mathrm{BC}}(\Theta)
 =-\mathbb E_{(h,u^*)\sim\mathcal D}\log\pi_\Theta(u^*\mid h).
 \label{eq:bc}
\end{equation}
The targets capture how the harness operates the LLM: its request
assembly, resource selection, and execution decisions.
Corrective demonstrations on histories generated by the controller itself
follow dataset aggregation \citep{dagger}.

This initialization transfers a useful coordination policy before outcome-based
optimization begins. It is particularly important for long-horizon tasks:
early interface errors can prevent a controller from reaching the states at
which higher-level choices matter. We retain a frozen BC checkpoint as the
reference policy throughout evaluation. The initialization lineage and fitting
configuration are given in Appendix~\ref{app:implementation}.

\subsection{Outcome-Based Optimization}
\label{sec:feedback}
For remaining return $G_t$ and a history-dependent baseline $b(h_t)$, the
score-function gradient is
\begin{equation}
 \nabla_\Theta\mathcal J
 =\mathbb E\left[\sum_{t<T}\nabla_\Theta
 \log\pi_\Theta(u_t\mid h_t)(G_t-b(h_t))\right].
 \label{eq:gradient}
\end{equation}
Only the controller likelihood is differentiated. The frozen model and execution
environment determine the sampled returns, so their gradients are unnecessary.
The probability belongs to the control that was generated, including its
operation and arguments; expansion of a reference is part of the transition.
Appendix~\ref{app:gradient} gives the trajectory derivation.

\textbf{Group-relative advantages.}
For each training task, we sample a group of $G=4$ trajectories from the
current controller and score them with the binary evaluator outcome $R_i$.
We consider two group baselines: the leave-one-out advantage
$A_i=R_i-\frac{1}{G-1}\sum_{k\neq i}R_k$ (RLOO; \citealp{rloo}) and the
group-normalized advantage $A_i=(R_i-\bar R)/(\sigma_R+\epsilon)$ (GRPO;
\citealp{grpo}). Both require no learned critic, which is attractive when a
single long-horizon episode contains hundreds of controls. Groups whose members
share the same outcome carry no relative signal and are skipped. Each advantage
multiplies all controller tokens of its trajectory, averaged over the
trajectory's tokens, inside a clipped PPO surrogate that uses the recorded
behavior probabilities \citep{ppo}.

\textbf{Conservative, verified updates.}
One parameter update changes every decision of a long episode, so we keep
learning close to the inherited competence. A small imitation term (weight
$0.05$) on training-task demonstrations keeps the controller close to its
initialization, analogous to the pretraining mixture used in RLHF
\citep{instructgpt}. A candidate update is accepted only if its sampled KL
and clipping diagnostics stay within fixed trust bounds and the surrogate
improves; otherwise parameters and optimizer state are restored and training
stops. The result is a small number of conservative, verified policy updates.

\textbf{Exploration at the operation interface.}
Equation~\ref{eq:factor} also separates two sources of sampling variation.
The operation distribution can use temperature $\beta_o$, while argument
generation uses $\beta_b$. Raising $\beta_o$ changes the range of operations
considered without simultaneously heating every token of their arguments.
The factorization therefore provides both a learning interface and a way to
localize exploration, which we measure with the operation head of the
hidden-state controller in Section~\ref{sec:exploration}.

\subsection{An Initialization-Preserving Residual for the Hidden-State Controller}
\label{sec:residual}
\begin{figure}[t]
\centering
\includegraphics[width=\linewidth]{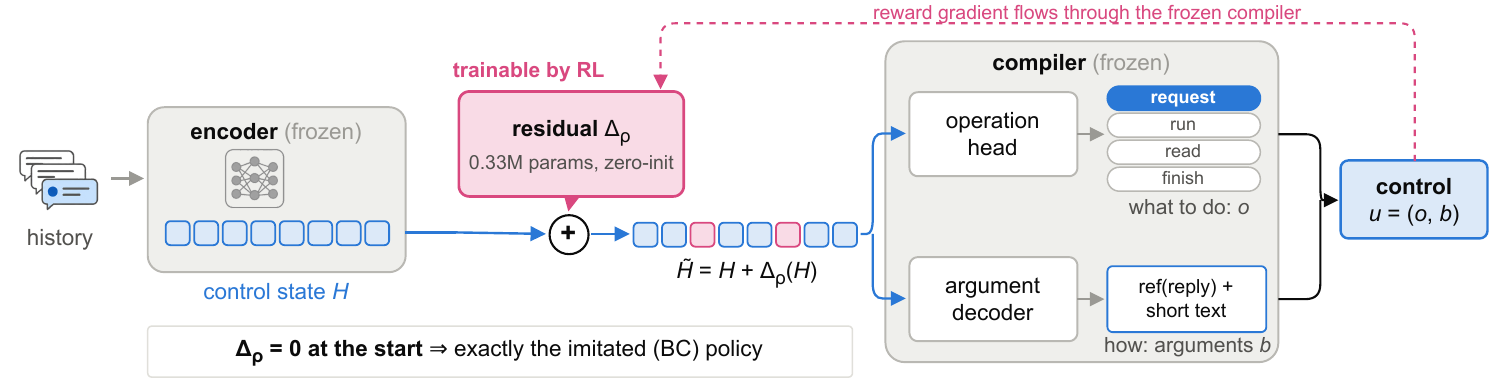}
\caption{\textbf{Reward learning changes only a small residual on the control
state.} The encoder and compiler are frozen after imitation. A trainable
residual $\Delta_\rho$ perturbs the control state $H$, and the perturbed state
$\widetilde H$ feeds both the operation head (what to do) and the argument
decoder (how to do it). Reward gradients reach the residual through the frozen
compiler. Because $\Delta_\rho=0$ at the start, learning begins exactly from the
BC policy.}
\label{fig:residual}
\end{figure}

For reward learning with the hidden-state controller, we freeze the BC encoder,
adapter, operation head, and compiler. A state-conditioned residual modifies the control states:
\begin{equation}
 \begin{aligned}
 \widetilde H_t&=H_t+\Delta_\rho(H_t),\\
 \Delta_\rho(H)&=\alpha s(H)\odot
 \tanh\!\left(W_{\mathrm{up}}\operatorname{GELU}
 (W_{\mathrm{down}}\operatorname{LN}(\widehat H))\right).
 \end{aligned}
 \label{eq:residual}
\end{equation}
Biases are implicit. $\widehat H$ uses fixed BC feature standardization, and
$s(H)$ is a detached per-register RMS scale. The residual has rank 64,
amplitude $\alpha=0.05$, and 330,304 trainable parameters. Its output feeds both
the operation head and the argument compiler (Figure~\ref{fig:residual}). Thus one learned perturbation can
coordinate what operation is chosen and how that operation is expressed.

The final projection and bias initialize to zero. For fixed sampling and
execution rules, this implies:
\begin{equation}
 \Delta_{\rho_0}(H)=0
 \quad\Longrightarrow\quad
 \pi_{\rho_0}(u\mid h)=\pi_{\mathrm{BC}}(u\mid h)
 \quad\Longrightarrow\quad
 p_{\rho_0}(\tau)=p_{\mathrm{BC}}(\tau).
 \label{eq:initialization}
\end{equation}
The first implication follows because both compiler factors receive the same
inputs. The second follows by multiplying the equal policy factors with the
shared conditional transition kernels. This gives reward learning a precise
starting policy, including its interaction with a stochastic LLM.

The elementwise bound $|\Delta_\rho(H)_{ij}|\leq\alpha s(H)_i$ sets the scale
of the representation change relative to each BC register. Freezing the
compiler weights preserves its learned realization mechanism while allowing
gradients through its computation into the residual. The reward-trainable
module is thus small relative to the base model, and its changes stay attached
to a well-defined control state.

\textbf{Credit through the compiler.}
Let $s_o$ and $s_b$ denote the log probabilities of the sampled operation and
arguments, respectively. With $J_\rho$ the Jacobian of the perturbed control
states with respect to the residual parameters, the local score decomposes as
\begin{equation}
 \nabla_\rho\log\pi_\rho(u\mid h)
 =J_\rho^{\top}\left(\nabla_{\widetilde H}s_o+
 \nabla_{\widetilde H}s_b\right).
 \label{eq:local-gradient}
\end{equation}
Both signals act on the same residual, even though their compiler weights are
fixed. This lets us measure whether task feedback reaches operation selection
and tune its exploration separately.

\textbf{Training objective.}
The residual is trained with the outcome-based procedure of
Section~\ref{sec:feedback}. Because its initialization already preserves the BC
policy exactly, we use no imitation term, and we normalize by a fixed token
divisor ($4096$), which keeps shared early decisions from receiving
length-dependent weights (Appendix~\ref{app:gradient}).

\begin{algorithm}[t]
\caption{HarnessNet initialization and outcome-based learning}
\label{alg:training}
\begin{algorithmic}[1]
\Require Frozen LLM $q$, kernel $K$, training tasks, harness demonstrations
\State Fit the controller $\pi_\Theta$ by behavioral cloning (Eq.~\ref{eq:bc})
\State Hidden-state variant: freeze BC components; add $\Delta_\rho$ with zero output projection
\For{each update round}
  \For{each training task}
    \State Sample $G$ trajectories with $\pi_\Theta$; record behavior probabilities
    \State Score outcomes with the evaluator; compute group-relative advantages
  \EndFor
  \State Propose a clipped policy-gradient update (plus an imitation term for direct-text)
  \State Accept if trust checks pass and the surrogate improves; otherwise restore and stop
\EndFor
\State Evaluate the final controller from task start on development tasks
\end{algorithmic}
\end{algorithm}

\section{Experiments}
\label{sec:experiments}
We evaluate whether the harness can be learned as a control policy
around a frozen LLM. We ask three questions: whether behavioral cloning can
inherit a competitive engineered harness; whether task-level outcome feedback
can improve the controller beyond imitation; and what learning changes in the
controller's operation choices, execution behavior, and interaction budget use.

\subsection{Experimental Setup}
We use AppWorld \citep{appworld}, where agents complete everyday tasks by
operating applications through executable interactions. The development set
contains 57 tasks from 19 task families with three variants each. Controllers
derive from Qwen3.5-4B with LoRA adapters (rank 64) and operate a frozen
\texttt{deepseek-v4-flash} LLM with temperature zero and an
8,000-token response limit. Each task allows 40 LLM requests, 80 environment
executions, 256 controls, and 1,800 seconds. The metric is evaluator task
success. The engineered reference is the Meta-Harness artifact
\citep{metaharness}, run in our runtime under the same budgets.

The task-level experiments use the direct-text controller. Reinforcement
learning starts from its BC checkpoint and uses 12 training tasks
drawn from families disjoint from the development set. Each task contributes
four rollouts at sampling temperature 1.0, giving 48 training trajectories in
total. RLOO and GRPO training share these rollouts, the imitation data, the
minibatch order, and all trust bounds, and differ only in their advantage
estimator. No development task is used for gradients. All controllers are
evaluated from the initial task state at temperature 0.7; within an
evaluation round, all controllers share tasks, seeds, and budgets.
Further details are given in Appendix~\ref{app:implementation}.

\subsection{Main Results}
\begin{table}[t]
\centering
\caption{Task success on the complete AppWorld development set (57 tasks).
Within each evaluation round, all controllers share tasks, seeds, the frozen
LLM, and execution budgets. Wins/losses are paired against the BC
controller of the same round.}
\label{tab:main}
\begin{tabular}{llrrc}
\toprule
Round & Controller & Success & Rate (\%) & Wins/losses vs.\ BC\\
\midrule
\multirow{2}{*}{I}
 & Meta-Harness (engineered) & 49/57 & 86.0 & 3/3\\
 & HarnessNet (BC) & 49/57 & 86.0 & ---\\
\midrule
\multirow{3}{*}{II}
 & HarnessNet (BC) & 47/57 & 82.5 & ---\\
 & HarnessNet + RLOO (6 updates) & 49/57 & 86.0 & 8/6\\
 & HarnessNet + GRPO (2 updates) & \textbf{52/57} & \textbf{91.2} & \textbf{7/2}\\
\bottomrule
\end{tabular}
\end{table}

\textbf{A neural controller inherits a competitive harness.}
In Round I of Table~\ref{tab:main}, the BC controller completes 49 of 57 tasks,
exactly matching the engineered Meta-Harness. The two agents solve different
subsets: each succeeds on three tasks the other misses. The student thus
acquires a competitive coordination policy without reproducing every Meta-Harness
trajectory, and it does so with similar reliance on the LLM
(1,249 versus 1,260 LLM requests over the development set). Request construction,
history reuse, dispatch, and stopping are all carried out by one learned policy
through the shared control interface.

\begin{figure}[t]
\centering
\includegraphics[width=\linewidth]{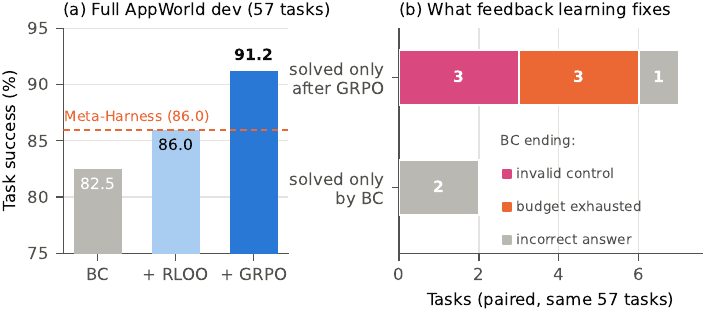}
\caption{\textbf{Task feedback lifts the neural harness beyond imitation and
beyond the engineered harness.} (a) Success on all 57 AppWorld development
tasks under identical tasks, seeds, and budgets. Two GRPO updates raise
the BC controller from 82.5\% to 91.2\%; the dashed line marks the engineered
Meta-Harness. (b) Paired outcomes against BC. Six of the seven tasks newly
solved after learning are ones on which BC ended with an invalid control or an
exhausted interaction budget.}
\label{fig:results}
\end{figure}

\textbf{Task feedback improves the controller beyond imitation.}
Round II compares learned controllers with their own initialization under
identical conditions. Figure~\ref{fig:results}a shows that GRPO training
raises success from 82.5\% to 91.2\%, a gain of 8.8 points, with seven tasks
gained and only two lost. The resulting controller also exceeds the 86.0\% of
the engineered harness. This improvement comes from two accepted updates
computed on 48 training rollouts: a small amount of outcome feedback, from
training tasks outside the evaluated families, suffices to move a harness
policy that was fitted to imitate an engineered one. RLOO, trained on the same
rollouts, reaches 86.0\%. With identical data, group normalization yields the
larger gain with fewer accepted updates. Normalization rescales each group by
its outcome spread, which enlarges the update from groups in which a single
rollout contrasts with the other three.

\subsection{What Does Feedback Learning Change?}
Figure~\ref{fig:results}b decomposes the paired outcomes. Of the seven tasks
that only the learned controller solves, BC had terminated three with an
invalid control and three by exhausting its LLM-request or time budget; only
one was an incorrect answer returned normally. Across the development set, episodes
that the controller closes deliberately rise from 51 to 55, while terminations
by invalid control or exhausted budget fall from six to two. Feedback learning
thus improves how the controller operates the agent: it issues controls the
runtime can execute, and it reaches a decision within the available
interactions. Both properties are harness competences rather than capabilities
of the frozen LLM, which is unchanged across all controllers.

The gains are also coherent at the family level. All three variants of one
task family, each failed by BC, are solved after learning; the variants differ
in content but share a coordination structure. Learning repairs all three,
indicating that it changed how the controller handles this shared structure. On one newly solved task
(Figure~\ref{fig:episode}), the learned controller succeeds with 18 LLM
requests where BC spent 36 without success.

\subsection{Directing Exploration at the Level of Operations}
\label{sec:exploration}
Group-relative learning can only reinforce behavior that sampling proposes.
The factorized compiler of the hidden-state controller lets us measure this
at the level of operations. In a sampled hidden-state training batch, only two
of 1,187 controls select an operation different from the BC greedy choice, and
at 20 designated high-temperature positions the total probability of an
alternative operation is $6.66\times10^{-6}$. After imitation, token-level
sampling varies how a control is written far more than which
operation is chosen.

\begin{figure}[t]
\centering
\includegraphics[width=.85\linewidth]{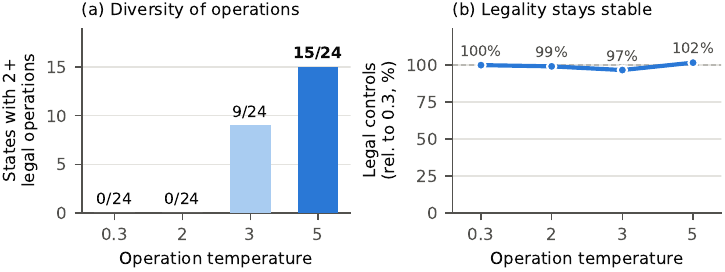}
\caption{
\textbf{Operation temperature increases decision-level exploration without
destabilizing control generation.}
We calibrate the factorized sampler on 24 training states with eight samples per
state, while keeping the argument temperature fixed at 0.3. 
(a) Increasing the operation temperature expands the number of states in which
sampling produces two or more distinct legal operations, from 0/24 at low
temperature to 15/24 at temperature 5. 
(b) The legal-control rate, relative to operation temperature 0.3, remains
stable across the same range, indicating that
operation-level exploration can be increased without substantially degrading
control validity.
}
\label{fig:exploration}
\end{figure}

The operation factor in Equation~\ref{eq:compiler} provides a direct remedy.
We calibrate the factorized sampler on 24 training states with eight samples
each, holding argument temperature at 0.3. Figure~\ref{fig:exploration} shows
that at an operation temperature of 0.3, none of the states has two distinct
legal operations; raising it to 3 and 5 expands this coverage to nine and 15
states. The legal-control rate stays essentially unchanged. Operation diversity and argument randomness can therefore be set
independently, which places exploration at the level where the policy decides
how to use the agent: whether to request, inspect, dispatch, or finish.

\section{Discussion}
\label{sec:discussion}
\textit{Why limited feedback can suffice.}
Imitation gives the controller the basic competence needed to run an episode:
executable controls, valid references, and a reasonable order of operations.
Outcome feedback then only needs to adjust the decisions that separate success
from failure. By comparing multiple attempts on the same task, the learning
signal focuses on choices such as recovering after a rejected command or stopping
before the budget is exhausted. This helps explain why only 48 rollouts and a
few conservative updates can change task outcomes.

\textit{Engineered harnesses as teachers.}
HarnessNet does not replace harness engineering or search; it uses them as
teachers. Hand-written or searched harnesses provide reliable demonstrations,
while outcome feedback adapts their behavior to cases the fixed program did not
handle well. In this sense, engineering, search, and learning are complementary:
engineering supplies the starting policy, and learning improves it from
execution outcomes.

\textit{Limitations and outlook.}
Experiments focus on AppWorld with one frozen LLM, enabling a controlled
comparison under matched budgets. Broader evaluation across environments, tools,
and model families is needed to test transfer. Since HarnessNet interacts with
the LLM only through requests and responses, the formulation is not tied to a
specific model implementation. Larger task sets, longer training, and more
targeted operation-level exploration are natural directions for extending the
observed gains further.

\section{Conclusion}

This work considers whether the control layer of an LLM agent can be learned
directly from experience. To this end, we introduce \method{}, a neural harness
that turns hand-written control logic into a learned feedback controller while
keeping the underlying LLM frozen. The controller reads the interaction history,
issues executable controls that can refer to earlier text, and separates what to
do from how to do it. It is first initialized by imitating an engineered harness
and then improved from task outcomes, without gradients through the LLM or
environment. On AppWorld, imitation alone matches the engineered Meta-Harness at
86.0\% success, and two reward-driven updates from 48 training rollouts raise
success to 91.2\%, mainly by reducing invalid controls and budget exhaustion.
Together, these results show that the harness is not merely implementation
detail: learning how to request the model, execute proposed commands, reuse
observations, and stop can improve long-horizon agent performance without
updating the LLM. This suggests a complementary path for building stronger
agents, where progress comes not only from stronger models, but also from
learned mechanisms for running them effectively.

\subsection*{AI Use Statement}
Generative AI tools assisted code implementation,
experimental analysis, and manuscript polishing.
The icons in Figures~\ref{fig:overview} and~\ref{fig:residual} were generated with an image-generation model. 
Quantitative plots are generated from recorded measurements. The authors are responsible for the content and interpretation of the work.

\subsection*{Ethics Statement}
Experiments use AppWorld benchmark application data in isolated execution
environments. Permissions, execution limits, and checks that executed commands originate from the LLM
remain outside the learned controller. Released artifacts should exclude
credentials.

\subsection*{Reproducibility Statement}
The appendices specify controller configurations, initialization, task sets,
learning objectives, and evaluation procedures. Figures use the same numerical
records as the corresponding results. Experiments record checkpoint and source
identities; reproduction additionally requires access to the frozen LLM and execution environment.

\bibliography{iclr2027_conference}
\bibliographystyle{iclr2027_conference}

\clearpage
\appendix
\section{Policy Semantics and Gradient Derivation}
\label{app:gradient}
We derive the outer-policy gradient using standard likelihood-ratio reasoning
\citep{policygradient,suttonbarto2018}. Assume a parameter-independent task
distribution and
fixed conditional LLM, materialization, and environment kernels;
differentiable policy probabilities on the sampling support; a bounded horizon;
integrable returns; and a valid interchange of derivative and expectation.
The transition kernel includes the runtime response to invalid controls.

Writing the trajectory in terms of legal histories and emitted controls gives
\begin{equation}
 p_\Theta(\tau)=p_0(h_0)\prod_{t<T}\pi_\Theta(u_t\mid h_t)
 P(h_{t+1}\mid h_t,u_t).
\end{equation}
Here $P$ includes mechanical expansion, request or execution dispatch, rejection,
and stopping. It is fixed conditional on its arguments, including when a step
does not invoke the LLM. For total reward $\mathcal R(\tau)$,
\begin{align}
 \nabla_\Theta\mathcal J
 &=\int\mathcal R(\tau)\nabla_\Theta p_\Theta(\tau)\,d\tau\\
 &=\mathbb E\left[\mathcal R(\tau)\sum_{t<T}
 \nabla_\Theta\log\pi_\Theta(u_t\mid h_t)\right].
\end{align}
Past rewards have zero expected contribution to a later action score, and an
action-independent baseline can be subtracted because
$\mathbb E_{u\sim\pi_\Theta}[\nabla_\Theta\log\pi_\Theta(u\mid h)]=0$.
This yields Equation~\ref{eq:gradient}. A learned baseline, if used, is a
stopped-gradient control variate in the actor objective. Terminal reward is
counted once, and padding after absorption has no further policy decision.

\paragraph{Emitted versus expanded controls.}
If several controls materialize to the same action $a$, its probability is
$\sum_{u:\Phi(h,u)=a}\pi_\Theta(u\mid h)$. The token probability of the expanded
request is generally different. We score the sampled control before
materialization, yielding a valid estimator for the composed trajectory objective.

\paragraph{The implemented sampling distribution.}
For argument token logits $\ell$, grammar mask $\chi$, and temperature $\beta$,
\begin{equation}
 \widetilde p(k\mid h,w)=
 \frac{\chi(k;h,w)\exp(\ell_k/\beta)}
 {\sum_j\chi(j;h,w)\exp(\ell_j/\beta)}.
\end{equation}
The operation factor uses its own recorded categorical probability. Tokens
fixed by the control format have probability one. The learner recomputes these
probabilities with the same mask, temperature, and stopping rule used during
collection. PPO uses the
recorded behavior probabilities to construct its clipped surrogate objective.

\paragraph{Deterministic control registers.}
For $H=F_\theta(h;R)$ and $Z=A_\phi(H)$, differentiating through a frozen local
compiler still yields gradients with respect to $Z$ and $H$. In the residual
experiments only the residual parameters are updated; the cached encoder,
registers, adapter, operation head, and compiler weights stay fixed. If instead
one samples a latent token sequence $v$ with a parameter-dependent distribution,
the joint score must also contain $\nabla\log p_\theta(v\mid h)$. The current
deterministic-register residual does not introduce that additional sampling
term: its score is fully determined by the compiler operation and argument
probabilities.

\paragraph{Group advantage and normalization.}
For four returns $R_i$, the leave-one-out advantage is
$A_i=R_i-\frac{1}{3}\sum_{k\ne i}R_k$. The fixed-divisor residual objective is
\begin{equation}
 \widehat L=\frac{1}{4C}\sum_{i=1}^4\sum_{j=1}^{L_i}
 \min\!\left(\rho_{ij}A_i,
 \operatorname{clip}(\rho_{ij},1-\epsilon_-,1+\epsilon_+)A_i\right),
 \quad C=4096.
\end{equation}
Trajectory-token normalization instead divides each trajectory's token sum by
its own $L_i$. Although $\sum_i A_i=0$, in general
$\sum_i A_i/L_i\ne0$: identical early controls may receive a nonzero aggregate
coefficient because later trajectory lengths differ. A shared divisor keeps
the per-token scale constant across group members. At the behavior policy,
identical score terms therefore cancel according to $\sum_i A_i=0$.

\section{Implementation and Initialization}
\label{app:implementation}
\begin{table}[ht]
\centering
\caption{Reinforcement learning of the direct-text controller.}
\label{tab:rlconfig}
\begin{tabularx}{\linewidth}{lY}
\toprule
Component & Configuration\\
\midrule
Controller & Qwen3.5-4B with LoRA (rank 64, $\alpha=128$), initialized from BC\\
LLM & Frozen \texttt{deepseek-v4-flash}, temperature 0\\
Training data & 12 training tasks $\times$ 4 rollouts, sampling temperature 1.0\\
Reward & Binary evaluator success\\
Advantage & RLOO or GRPO group normalization, $G=4$\\
Surrogate & Token-level clipped PPO, $\epsilon=0.2$, behavior-probability replay\\
Imitation term & Weight 0.05 on training-task demonstrations\\
Optimizer & AdamW, learning rate $10^{-6}$, gradient clipping 1.0\\
Updates & Batches of 8 trajectories, at most 6 accepted updates\\
Trust checks & Sampled KL $\le 0.01$ (mean) and $\le 0.1$ (per action); PPO clip fraction $\le 0.1$\\
Evaluation & From task start, temperature 0.7, same budgets for all controllers\\
\bottomrule
\end{tabularx}
\end{table}

\begin{table}[ht]
\centering
\caption{Hidden-state residual configuration. Reward learning updates the
residual while preserving the BC encoder and compiler.}
\begin{tabularx}{\linewidth}{lY}
\toprule
Component & Configuration\\
\midrule
Encoder family & Qwen3.5-4B initialization with learned control registers\\
Control positions & 128\\
Compiler input & Control states and a fixed description of the control format\\
Compiler factors & Learned operation head; autoregressive argument decoder\\
Conditioning & Soft prefix and final hidden-state modulation\\
Residual & Rank 64, amplitude 0.05, zero-initialized final projection\\
Reward-trainable parameters & 330,304 residual parameters\\
Frozen during residual RL & Encoder, registers, adapter, operation head, compiler\\
Control generation cap & 8,192 tokens\\
Reward & $0.8\,\mathrm{success}+0.2\,\mathrm{test\ fraction}-0.02\min(n_{\mathrm{reject}},5)$\\
Auxiliary losses & None\\
Residual normalization & Fixed token divisor 4096; complete four-member groups\\
\bottomrule
\end{tabularx}
\end{table}

The operation head standardizes a concatenation of the first register, mean
register, last register, and mean of the first eight registers, and predicts
the operation; the remaining tokens of the control come from the argument
decoder. A reference addresses an earlier resource either by absolute position
or relative to the current step, for example the most recent LLM reply. The
runtime resolves it to an absolute position before execution and rejects
references to missing resources.

The residual standardizes BC features and applies a rank-64 nonlinear update
scaled by the RMS of each register. The compiler runs in FP32 to retain
numerical precision for small residual updates. BC training adapts decoder LoRA
weights \citep{lora}, which stay frozen during residual learning.

\paragraph{Runtime operations.}
The runtime exposes operations to request an LLM reply, execute a shell
command, read or capture terminal output, check whether a process is still
running, and finish. Only requests invoke the LLM. The controller decides what
each request contains, which command to execute, and when to stop. A command
proposed in an earlier LLM reply can be executed without a new request; the
runtime executes only commands that the LLM produced earlier in the episode,
together with one fixed read-only inspection at the start of each episode.

\paragraph{Initialization.}
The direct-text controller is initialized by behavioral cloning on
demonstrations produced by engineered harnesses (ACE and Meta-Harness;
\citealp{ace,metaharness}), followed by corrective demonstrations on histories
generated by the controller itself \citep{dagger}. The hidden-state controller
is trained on demonstrations from the same source. Reinforcement learning
introduces no new demonstrations. Training and evaluation task families are
specified in Appendix~\ref{app:evidence}.

\section{Experimental Details and Additional Results}
\label{app:evidence}
\paragraph{Development set.}
The 57 development tasks comprise 19 families with three variants each. All
episodes are scored by the AppWorld evaluator (\texttt{0.1.4.dev0}). Evaluation round I compares the BC controller with
Meta-Harness; round II compares the BC controller with the RLOO and
GRPO controllers derived from it, using a fresh controller sampling seed.
Infrastructure failures (transport errors before a response) are re-run under
a fixed replacement policy; policy failures, invalid controls, and exhausted
budgets are never re-run.

\paragraph{Reinforcement learning.}
Training uses 12 tasks from families disjoint from the development set,
with four rollouts per task at temperature 1.0 (48 trajectories). The collection contains 3,380 controller
generations and 358,520 sampled tokens, whose behavior probabilities are
replayed exactly by the learner before optimization. RLOO accepts six updates;
GRPO accepts two, after which its third candidate fails the acceptance
test and training stops. The reported GRPO controller is therefore the final
checkpoint of its run rather than a checkpoint selected on development outcomes.

\paragraph{Paired outcomes.}
Against the round-II BC controller, GRPO training wins seven tasks and
loses two (48 ties); RLOO wins eight and loses six (43 ties). Episodes closed by the
controller rise from 51 (BC) to 55 (GRPO); terminations by invalid
control fall from three to one, and budget terminations from three to one.

\paragraph{Operation-level exploration.}
The calibration of Figure~\ref{fig:exploration} uses 24 predeclared training
states (eight request states, eight states just before stopping, and eight states
following a runtime rejection), eight samples per state and profile. At
operation temperatures $\{0.3,2,3,5\}$ with argument temperature 0.3, the legal-control
rate relative to temperature 0.3 is $\{100,99,97,102\}\%$, and the states with
two legal operations number $\{0,0,9,15\}/24$. The operation statistics in
Section~\ref{sec:experiments} are computed on the 1,187 controls of a sampled
hidden-state training batch, using the recorded operation probabilities.

\paragraph{Per-task outcomes.}
Table~\ref{tab:pertask} lists every development task. The GRPO controller
solves all three variants of 16 of the 19 task families, compared with 14 for
its BC initialization; the family \texttt{68ee2c9}, failed in all three
variants by BC, is solved in all three after learning.

\begin{table}[!ht]
\centering
\caption{Per-task outcomes on the AppWorld development set. Each row is one
task family; the three marks give its three variants in order
(\ok\ success, \no\ failure). Within each evaluation round, all controllers
share tasks, seeds, the frozen LLM, and execution budgets. The last row counts
families whose three variants are all solved.}
\label{tab:pertask}
\vspace{4pt}
\small
\begin{tabular}{lccccc}
\toprule
 & \multicolumn{2}{c}{Round I} & \multicolumn{3}{c}{Round II}\\
\cmidrule(lr){2-3}\cmidrule(lr){4-6}
Task family & Meta-Harness & BC & BC & + RLOO & + GRPO\\
\midrule
\texttt{0d8a4ee} & \ok\ok\ok & \ok\ok\ok & \ok\ok\ok & \ok\ok\ok & \ok\ok\ok\\
\texttt{23cf851} & \ok\ok\ok & \ok\ok\ok & \ok\ok\ok & \ok\ok\ok & \ok\ok\ok\\
\texttt{37a8675} & \ok\ok\no & \no\ok\no & \no\no\ok & \ok\no\no & \ok\no\no\\
\texttt{383cbac} & \ok\no\no & \ok\no\ok & \ok\ok\no & \ok\no\ok & \ok\no\ok\\
\texttt{396c5a2} & \ok\ok\ok & \ok\ok\ok & \ok\ok\ok & \ok\ok\ok & \ok\ok\ok\\
\texttt{3ab5b8b} & \no\no\no & \no\no\no & \no\no\ok & \ok\ok\no & \no\no\ok\\
\texttt{4ec8de5} & \ok\ok\no & \ok\no\ok & \ok\ok\ok & \ok\no\ok & \ok\ok\ok\\
\texttt{4fab96f} & \ok\ok\ok & \ok\ok\ok & \ok\ok\ok & \ok\ok\ok & \ok\ok\ok\\
\texttt{50e1ac9} & \ok\ok\ok & \ok\ok\ok & \ok\ok\ok & \ok\ok\ok & \ok\ok\ok\\
\texttt{530b157} & \ok\ok\ok & \ok\ok\no & \ok\ok\ok & \ok\no\ok & \ok\ok\ok\\
\texttt{57c3486} & \ok\ok\ok & \ok\ok\ok & \ok\ok\ok & \ok\ok\ok & \ok\ok\ok\\
\texttt{6171bbc} & \ok\ok\ok & \ok\ok\ok & \ok\ok\ok & \ok\ok\ok & \ok\ok\ok\\
\texttt{68ee2c9} & \ok\ok\ok & \ok\ok\ok & \no\no\no & \ok\ok\ok & \ok\ok\ok\\
\texttt{6bdbc26} & \ok\ok\ok & \ok\ok\ok & \ok\ok\ok & \ok\ok\ok & \ok\ok\ok\\
\texttt{6c2c621} & \ok\ok\ok & \ok\ok\ok & \ok\ok\ok & \ok\ok\ok & \ok\ok\ok\\
\texttt{b119b1f} & \ok\ok\ok & \ok\ok\ok & \ok\ok\ok & \ok\ok\ok & \ok\ok\ok\\
\texttt{d4e9306} & \ok\ok\ok & \ok\ok\ok & \ok\ok\ok & \ok\ok\ok & \ok\ok\ok\\
\texttt{df61dc5} & \ok\no\ok & \ok\ok\ok & \no\no\ok & \no\ok\no & \ok\ok\ok\\
\texttt{fac291d} & \ok\ok\ok & \ok\ok\ok & \ok\ok\ok & \ok\ok\ok & \ok\ok\ok\\
\midrule
Tasks solved & 49/57 & 49/57 & 47/57 & 49/57 & 52/57\\
Families fully solved & 14/19 & 14/19 & 14/19 & 13/19 & 16/19\\
\bottomrule
\end{tabular}
\end{table}

\paragraph{Resource accounting.}
In round I, BC and Meta-Harness episodes use 1,249 and 1,260 LLM requests.
In round II, BC, RLOO, and GRPO use 1,210, 1,325, and 1,288 LLM
requests, all within the same per-task budget. Outcome-based learning is
inexpensive: collecting the 48 training rollouts takes 1.8 hours of wall-clock
time, and the complete GRPO stage, including the rejected third candidate,
takes 1.5 hours on four NVIDIA H200 GPUs.

\section{Evaluation Protocol}
\label{app:protocol}
\paragraph{Task pairing.}
Controllers are evaluated on common task conditions, LLM services,
and execution budgets. Evaluation begins from the task initial state with the
selected checkpoint. Task success is obtained from the
environment evaluator. Controller termination and rejection counts are retained
as separate measurements.

\paragraph{Outcome inclusion.}
Invalid policy controls and valid but unsuccessful task outcomes remain in the
evaluation as failures. Infrastructure recovery is determined from the failure
class and uses a bounded replacement policy; recorded costs include replaced
attempts.

\paragraph{Probability consistency.}
Sampling-probability checks use the actual temperature, operation factor,
grammar mask, and stopping convention, so that the probabilities used by the
learner match those under which trajectories were collected. Checkpoint and
source identities are recorded with the resulting trajectories.

\paragraph{Data scope.}
The 57-task AppWorld development set is the evaluation benchmark. Training
tasks for reinforcement learning come from families that do not appear in this
set. Family-level grouping captures the dependence between task variants.

\end{document}